%% file: main.tex
\documentclass[11pt]{article}

\usepackage[preprint]{acl}

\usepackage{times}
\usepackage{latexsym}
\usepackage[T1]{fontenc}
\usepackage[utf8]{inputenc}
\usepackage{microtype}
\usepackage{inconsolata}
\usepackage{graphicx}
\usepackage{amssymb}
\usepackage{amsmath}
\usepackage{booktabs}
\usepackage{multirow}
\usepackage{algorithm}
\usepackage{algpseudocode}
\usepackage{tcolorbox}
\usepackage{verbatim}
\usepackage{enumitem}

\title{CoMeL: Core Entity-Driven Medical Knowledge Extraction with Large Language Models}

\author{
 \textbf{Linkun Feng\textsuperscript{1}},
 \textbf{Youwei Luo\textsuperscript{1}},
 \textbf{Bijiang Wang\textsuperscript{1}},
 \textbf{Yanhao Wang\textsuperscript{1,2}},
 \textbf{Panfeng Chen\textsuperscript{1}},
\\
 \textbf{Dan Ma\textsuperscript{1}},
 \textbf{Huarong Xu\textsuperscript{1}},
 \textbf{Mei Chen\textsuperscript{1}},
 \textbf{Hui Li\textsuperscript{1}},
\\
 \textsuperscript{1}State Key Laboratory of Public Big Data, College of Computer Science and Technology, Guizhou University
\\
 \textsuperscript{2}School of Data Science and Engineering, East China Normal University
\\
\small{
 \textbf{Correspondence:} \href{mailto:cse.huili@gzu.edu.cn}{cse.huili@gzu.edu.cn}
}
}

\begin{document}

\maketitle

\begin{abstract}
Constructing medical knowledge graphs (KGs) from textual corpora is important for clinical applications.
However, existing methods present two major limitations: (1) heavy reliance on manual annotation and (2) insufficient capabilities in identifying complex medical relationships without specific training.
In this paper, we propose CoMeL, a training-free framework that integrates the semantic understanding of large language models (LLMs) with core entity-driven subgraph expansion for medical knowledge extraction and validation.
Specifically, CoMeL performs entity-based iterative node expansion through multi-path relation retrieval, adopts a progressive evaluation framework with ambiguous relation disambiguation, semantic consistency checking, and entity type validation to enhance factual accuracy, and collaboratively utilizes LLMs with clustering for knowledge fusion.
Experiments on three public medical datasets and a curated pediatric corpus show that CoMeL improves the average F1-score by 5.82\% over baseline models for relation extraction, with a larger 11.51\% gain on datasets with multiple relation types, validating its effectiveness in medical knowledge extraction.
Our code and data are published anonymously at \url{https://anonymous.4open.science/r/CoMeL-anon-BF80/}.
\end{abstract}

\section{Introduction}

Medical knowledge extraction is a fundamental problem with broad clinical applications \citep{cui2025review}.
It involves identifying biomedical entities and their relationships from textual corpora, such as academic papers and clinical guidelines, to construct a knowledge graph (KG).
Specifically, a KG is a semantic network of nodes (entities) and edges (relations), typically represented as a set of triples, each consisting of an entity pair and the relation between them, capturing their interactions.
As such, a primitive operation in KG construction is to establish such triples.

In the medical domain, large amounts of specialized knowledge are still stored as unstructured text, leading to fragmented semantic associations and hindering downstream tasks.
To address this issue, systematic studies have examined how to organize medical knowledge in graph structures, including PubMed~\citep{roberts2001pubmed}, DrugBank \citep{wishart2006drugbank}, and UMLS \citep{bodenreider2004unified}, which have improved the reliability of medical knowledge.

Despite these efforts, structured knowledge extraction from medical corpora remains challenging.
Existing approaches still suffer from two major limitations.
First, they rely heavily on manual annotation and predefined rules \citep{xu2020building,chandak2023building}, which restricts their generalizability across diverse clinical scenarios.
Second, when no training data is available, they exhibit insufficient capability to extract complex semantic relations from content-rich, multifaceted medical texts.
In particular, they perform poorly on factual accuracy, significantly undermining the reliability of the constructed KGs.
Recent advances have sought to automate triple generation using large language models (LLMs) via prompting \citep{wei2023chatie} and code generation \citep{bi2024codekgc}, but these annotation-free approaches are still prone to knowledge omissions and factual errors.

To circumvent the substantial costs associated with data annotation and to enhance the reliability of knowledge extraction using LLMs, we propose a framework called \underline{Co}re entity-driven \underline{Me}dical knowledge extraction with \underline{L}LMs (\textbf{CoMeL}) in this paper.
Generally, CoMeL requires no training and utilizes LLMs for automated knowledge extraction and KG construction from medical corpora.

In summary, the main contributions of this paper include:
\begin{itemize}
    \item We propose a core entity-driven subgraph generation method that enables efficient, adaptive construction of medical KGs.
    \item We develop a three-stage progressive evaluation method, including ambiguous relation disambiguation, semantic consistency validation, and entity type constraint verification, which significantly enhances the reliability of knowledge extraction.
    \item We conducted extensive experiments across four datasets to demonstrate that CoMeL outperforms baseline models. In particular, it achieves an average F1-score improvement of 5.82\% over baseline models for relation extraction, with a more notable 11.51\% gain on datasets with multiple relation types.
\end{itemize}

\section{Related Work}
\label{sec:related}

Initially, knowledge extraction predominantly relied on predefined rules and clustering algorithms \citep{etzioni2004web, yates2007textrunner}, exhibiting critical limitations in adaptability and scalability.
Then, semi-supervised learning and multimodal feature integration were introduced \citep{shinyama2006preemptive, liu2011recognizing}, mitigating the reliance on expert-crafted rules but introducing new challenges such as error propagation.
Furthermore, deep learning models, e.g., CNNs, LSTMs, Transformers, and GNNs, revolutionized KG-related tasks such as named entity recognition \citep{huang2015bidirectional,ma2016end}, entity classification \citep{xu2018neural,ren2016label}, entity linking \citep{ganea2017deep,le2018improving}, and relation extraction \citep{zeng2015distant,zhou2016attention, chen2024relation, chen2025emge}.
Although these methods have improved knowledge extraction performance, they still require expensive labeled training data and suffer from poor generalization in open-domain scenarios.

Recently, LLM-based paradigms have been proposed for KG construction.
For example, QA4RE \citep{li2023revisiting} and ChatIE \citep{wei2023chatie} reformulated knowledge extraction as multi-turn conversations.
\citet{carta2023iterative} proposed an iterative multi-step prompting method for entity extraction, triple generation, and entity and predicate disambiguation.
EDC \citep{Zhang2024ExtractDC} implemented a KG construction framework that encompasses open information extraction, definition, and normalization. 
CodeKG \citep{bi2024codekgc} leveraged code generation prompts for knowledge acquisition by translating natural language descriptions into structured representations via programmatic intermediate forms.
These emerging paradigms eliminate the need to annotate large-scale datasets, thereby enabling automated construction.
However, they still struggle with significant knowledge gaps and factual errors, particularly in specialized domains such as biomedicine.

More detailed discussions of relevant literature are provided in Appendix~\ref{sec:appendix-survey}.

\begin{figure*}[t]
    \centering
    \includegraphics[width=.98\linewidth]{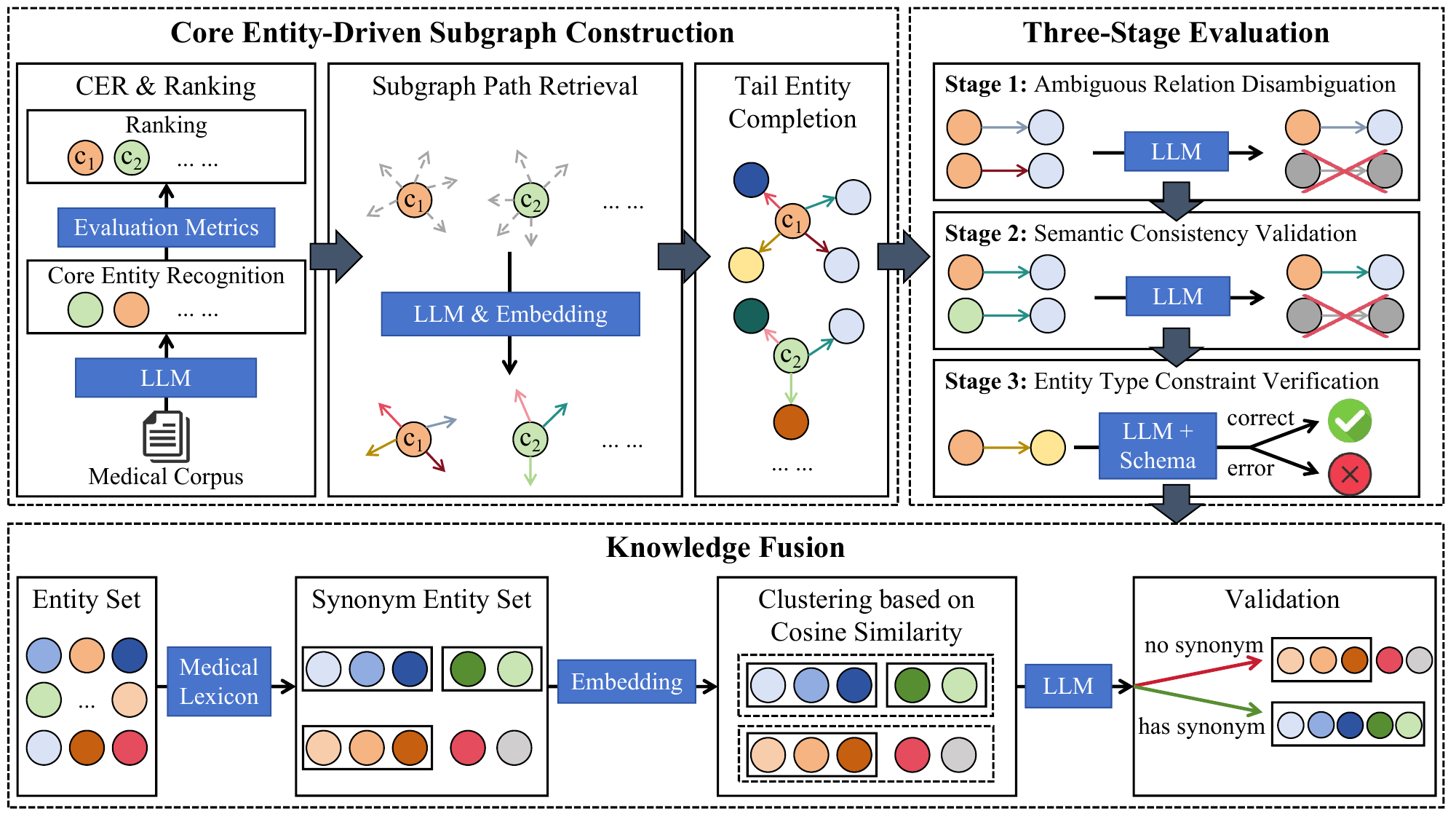}
    \caption{The overall framework of CoMeL, where CER stands for core entity recognition, arrows of different colors represent different types of relationships, and circles of different colors denote different types of entities.}
    \label{fig:2}
\end{figure*}

\section{Methodology}
\label{sec:comel}

In this section, we propose the CoMeL framework to progressively construct KGs using a medical subject heading-centric subgraph expansion.
As shown in Figure~\ref{fig:2}, the framework comprises two key components: (i) core entity-driven subgraph construction and (ii) a three-stage evaluation.
To mitigate cross--text entity ambiguity, we further devise a knowledge fusion module to disambiguate entity mentions extracted from different documents, thereby reducing redundancy.

\subsection{Subgraph Construction}
\label{CEDSC}
\label{cer and qr}

We first propose a core entity-driven subgraph construction method that leverages LLMs.
The method comprises three sub-procedures: core entity recognition (CER) and ranking, subgraph path retrieval, and tail entity completion.
Specifically, it begins by identifying the core entities within the text through semantic analysis to determine the principal subject of the description.
These entities are then ranked using predefined importance evaluation metrics.
Based on the assigned weights, it dynamically determines subgraph expansion paths centered on high-ranking entities, thereby minimizing the exploration of erroneous paths and enhancing the accuracy and efficiency of knowledge extraction.
Finally, it decomposes complex knowledge extraction tasks into sequential entity-relation completion problems, thereby enabling the direct construction of the desired subgraph from the text.

\paragraph{Core Entity Recognition and Ranking}
The raw medical text is preprocessed via hierarchical document segmentation, followed by core entity identification using structured chain-of-thought (CoT) \citep{Wei2022CoT} prompt-based LLMs.
However, at this stage, entities within the core entity set vary in importance.
The most salient entity often engages in more complex relationships, necessitating the exploration of a broader knowledge search space to enable comprehensive knowledge extraction.
In contrast, less central core entities typically involve simpler relational structures, warranting a constrained search space to minimize the exploration of erroneous paths and prevent the introduction of incorrect knowledge.
Therefore, to quantify entity importance and determine appropriate subgraph expansion paths for each entity, we design a multi-dimensional evaluation metric that jointly considers semantic saliency, contextual position, and frequency distribution.

\underline{(I) Semantic Saliency:}
The semantic saliency score for the $i$-th core entity is defined as
\begin{equation}\label{eq1}
    S_{\text{llm}}^{\text{ce}}(i) = |\mathcal{C}| - \text{S\_Idx}(c_i),
\end{equation}
where $|\mathcal{C}|$ represents the length of the core entity set $\mathcal{C}$, and $\text{S\_Idx}(c_{i})$ is the sorting index of the $i$-th core entity.
The relative significance is obtained through normalization, i.e.,
\begin{equation}\label{eq2}
    R_{\text{llm}}^{\text{ce}}(i) = \dfrac{S_{\text{llm}}^{\text{ce}}(i)}{\sum_{k = 1}^{|\mathcal{C}|}S_{\text{llm}}^{\text{ce}}(k)}.
\end{equation}

\underline{(II) Contextual Position:}
Building upon the observation that key narrative entities typically appear in the initial segments of paragraphs and exhibit higher frequency distributions, we implement an inverse weighting strategy to calculate the positional score for the $i$-th core entity:
\begin{equation}\label{eq3}
    S_{\text{pos}}^{\text{ce}}(i) = |T| - \text{T\_Idx}(c_i),
\end{equation}
where \( |T| \) denotes the length of the text $T$ and \( \text{T\_Idx}(c_i) \) represents the position of entity \( c_i \) within the text.
The normalized score is computed as
\begin{equation}\label{eq4}
    R_{\text{pos}}^{\text{ce}}(i) = \dfrac{S_{\text{pos}}^{\text{ce}}(i)}{\sum_{k=1}^{|\mathcal{C}|} S_{\text{pos}}^{\text{ce}}(k)}.
\end{equation}

\underline{(III) Frequency Distribution:}
This metric quantifies the frequency $S_{\text{fre}}^{\text{ce}}(i)$ of core entities within the text.
Its normalization is given as:
\begin{equation}\label{eq6}
    R_{\text{fre}}^{\text{ce}}(i) = \dfrac{S_{\text{fre}}^{\text{ce}}(i)}{\sum_{k=1}^{|\mathcal{C}|} S_{\text{fre}}^{\text{ce}}(k)}.
\end{equation}

The final scoring scheme is as follows:
\begin{equation*}
    {S}_{\text{final}}^{\text{ce}}\left( i\right)  = \alpha_1 {R}_{\text{llm}}^{\text{ce}}\left( i\right)  + \alpha_2 {R}_{\text{pos}}^{\text{ce}}\left( i\right) + \alpha_3 {R}_{\text{fre}}^{\text{ce}}\left( i\right)
\end{equation*}
\begin{equation}\label{eq8}
    RN_{\text{ce}}(i) = \left\lceil {S_{\text{final}}^{\text{ce}}(i)}/{S_{\max} \cdot RN_{\max}} \right\rceil.
\end{equation}
Here, ${S}_{\text{final}}^{\text{ce}}\left( i\right)$ denotes the final score of the $i$-th core entity, $RN_{\text{ce}}(i)$ represents the subgraph path expansion count for the $i$-th entity, $S_{\max}$ indicates the maximum final score among all core entities, $RN_{\max}$ is the preset maximum subgraph path expansion count, and $\lceil \cdot \rceil$ denotes the ceiling operator.
The setting of weights $\alpha_1, \alpha_2, \alpha_3$ and its rationale are provided in Appendix~\ref{sec:appendix-weight-analysis}.

\paragraph{Subgraph Path Retrieval}
Based on the ranking results of core entities, we adopt a hybrid retrieval strategy that combines LLMs and an embedding model to filter optimal subgraph expansion paths from the predefined schema.
The process comprises two critical steps.
First, it concatenates the text, subgraph path expansion count, predefined schema, and CoT prompts as input to the LLM.
This process yields the top $\lceil RN_{ce}(i) \rceil$ expansion paths (relation types) for the $i$-th core entity $c_{i}$ from the LLM.
Second, we retrieve the top $\lfloor RN_{ce}(i) \rfloor$ expansion paths of $c_{i}$ from the embedding model with minimal semantic distance to the text via cosine similarity in vector space.
Finally, the combination of LLM- and embedding-based expansion paths forms the set of subgraph paths $EP_{ce}(i)$.
Through this dual-channel hybrid retrieval strategy, the potential relationships in the text are explored to the greatest extent.

\paragraph{Tail Entity Completion}
Following the identification of core entities and subgraph expansion paths, the accurate extraction of tail entity nodes from the text is essential for constructing a complete subgraph.
To mitigate the prevalent issue of erroneous tail entity extraction associated with direct LLM prompting, we reformulate this task as a text-based sequential entity-relation completion task.
Meanwhile, a self-interrogation mechanism is introduced to augment LLMs' semantic comprehension of the source text, thereby facilitating more precise and comprehensive tail entity identification.

The process operates as follows:
The core entity, target relation, text, and CoT prompts are concatenated into a single input for the LLM.
This input formulation elicits cognitively coherent questions from the LLM.
For specialized domains or datasets, domain-specific question templates are employed.
Subsequently, the LLM generates answers to these contextually grounded questions, producing the candidate tail entities.
The final knowledge triples are then reconstructed by combining the core entity, target relation, and the extracted tail entities.

The full procedure of the subgraph construction is detailed in Algorithm~\ref{alg:subgraph} of Appendix~\ref{sec:appendix-alg1}.

\subsection{Three-Stage Evaluation}

To mitigate potential errors in relation extraction and entity recognition during subgraph construction, we propose an LLM-driven three-stage evaluation method.
This method progressively refines the subgraph through ambiguous relation disambiguation, semantic consistency validation, and entity type constraint verification, thereby significantly enhancing subgraph reliability.

\paragraph{Ambiguous Relation Disambiguation}
When the predefined schema contains semantic similarity relation sets, subgraph construction frequently assigns multiple semantically conflicting relations to the same head-tail entity pair.
Given that real-world entity pairs typically exhibit a single semantic relationship in a specific context, this stage employs CoT prompting to guide the LLM.
The LLM jointly encodes candidate conflicting relations with the source text to perform contextual reasoning, ultimately determining the single, contextually optimal relation and eliminating semantic ambiguities.

\paragraph{Semantic Consistency Validation}
The candidate triples after ambiguity resolution may still exhibit semantic deviations from the source textual evidence.
This phase constructs declarative statements, integrating candidate triples with the original text.
The LLM is prompted to perform in-depth semantic reasoning, evaluating whether each triple's meaning aligns with the textual facts and justifying its judgment.
Only triples verified as semantically consistent with the text are retained.

\paragraph{Entity Type Constraint Verification}
After the preceding stages, residual triples may still violate schema-defined constraints on entity types.
To address this, we introduce explicit verification of entity type consistency.
Guided by CoT prompting, the LLM infers implicit entity types from contextual semantics and assesses their conformity to the type specifications of the schema.
Only triples satisfying these schema constraints are retained.

The full procedure of the three-stage evaluation is detailed in Algorithm~\ref{alg:three_stage} of Appendix~\ref{sec:appendix-alg2}.

\subsection{Knowledge Fusion}

After the extraction of all triples, the fusion of entities that correspond to identical concepts yet vary in form is essential to reduce redundancy within the knowledge graph.
To this end, we propose a synergistic clustering method that integrates the LLM with the embedding model.
The specific procedure is as follows:
First, for each entity within the entity set, its corresponding synonyms are retrieved from a standard medical lexicon.
Subsequently, entity linking based on string matching is employed to form multiple synonym sets, each representing a group of synonym-confirmed entities.
However, this lexicon-based approach can only fuse a subset of entities; entities not covered by the medical lexicon remain unaddressed.

To overcome the above limitation, we implement deeper semantic-level entity fusion through the following four steps.
First, in a synonym set, the frequency of occurrence is tallied for each entity in the original corpus.
The entity with the highest frequency is designated as the representative entity for that set.
In cases of ties (multiple entities sharing the highest frequency), the LLM is asked to select the most commonly used or representative entity as the final representative.
Second, a pre-trained medical domain embedding model is employed to generate high-dimensional vector representations for all representative entities.
Third, a cosine similarity-based clustering algorithm is executed based on the vector representations of the representative entities, generating $k$ clusters of semantically similar entities.
Fourth, for each cluster, an LLM is leveraged to determine whether synonymy relationships exist among the entities within the cluster.
If the LLM confirms synonymy, entity fusion is performed, mapping all synonymous entities to the designated representative entity.
This method synergistically combines the strengths of character features (string matching) and deep semantic comprehension (LLMs and embedding models).
It significantly enhances both the coverage and accuracy of entity fusion, resulting in a disambiguated knowledge representation.

The full procedure of the knowledge fusion is detailed in Algorithm~\ref{alg:knowledge_fusion} of Appendix~\ref{sec:appendix-alg3}.

\section{Experiments}
\label{sec:results}

In this section, we conduct extensive experiments to answer the following three research questions:
\begin{itemize}
    \item \textbf{(RQ1)} How does CoMeL's performance compare to existing LLM-based methods in medical KG construction tasks?
    \item \textbf{(RQ2)} How does each module of CoMeL contribute to its overall performance?
    \item \textbf{(RQ3)} Does CoMeL exhibit generalizability across different LLMs?
\end{itemize}

\begin{table*}[t]
    \centering
    \footnotesize
    \setlength{\tabcolsep}{4.5pt}
    \renewcommand{\arraystretch}{1.05}
    \begin{tabular}{cccccccccccccc}
        \toprule
        \multirow{2}{*}{Metric} & \multirow{2}{*}{Method} & \multicolumn{3}{c}{CMeIE} & \multicolumn{3}{c}{Pediatrics} & \multicolumn{3}{c}{CDR} & \multicolumn{3}{c}{ADE} \\
        \cmidrule(lr){3-5} \cmidrule(lr){6-8} \cmidrule(lr){9-11} \cmidrule(lr){12-14}
        & & P & R & F1 & P & R & F1 & P & R & F1 & P & R & F1 \\
        \midrule
        \multirow{4}{*}{EM} & ChatIE & \underline{24.26} & \textbf{32.54} & \underline{27.80} & 36.63 & \underline{46.01} & \underline{40.79} & \underline{25.34} & 17.91 & 20.99 & 65.50 & 46.07 & 54.09 \\
                            & EDC & 19.55 & 16.48 & 17.88 & \underline{38.87} & 23.98 & 29.67 & \textbf{30.20} & \underline{31.03} & \textbf{30.61} & \textbf{69.74} & \textbf{68.99} & \textbf{69.36} \\
                            & CodeKG & 15.33 & 21.53 & 17.91 & 26.50 & 25.66 & 26.07 & 10.81 & 22.36 & 14.58 & 37.59 & 42.25 & 39.78 \\
                            & CoMeL (*Ours) & \textbf{33.53} & \underline{30.50} & \textbf{31.94} & \textbf{60.52} & \textbf{71.97} & \textbf{65.75} & 22.28 & \textbf{31.23} & \underline{26.01} & \underline{68.53} & \underline{65.39} & \underline{66.93} \\
        \midrule
        \multirow{4}{*}{PM} & ChatIE & \underline{31.40} & \textbf{43.74} & \underline{36.56} & \underline{44.04} & \underline{56.06} & \underline{49.33} & \textbf{41.19} & 29.01 & 34.04 & \textbf{93.51} & 77.35 & \textbf{84.67} \\
                            & EDC    & 23.10 & 19.53 & 21.17 & 44.03 & 27.12 & 33.57 & \underline{37.19} & 38.18 & \underline{37.68} & 83.35 & \textbf{85.22} & \underline{84.28} \\
                            & CodeKG & 19.99 & 28.41 & 23.47 & 36.12 & 35.33 & 35.72 & 19.84 & \underline{39.44} & 26.40 & 59.19 & 69.80 & 64.06 \\
                            & CoMeL (*Ours)  & \textbf{38.85} & \underline{35.78} & \textbf{37.25} & \textbf{62.64} & \textbf{74.44} & \textbf{68.03} & 35.34 & \textbf{48.23} & \textbf{40.79} & \underline{84.13} & \underline{82.75} & 83.44 \\
        \midrule
        \multirow{4}{*}{SM} & ChatIE & \underline{32.27} & \textbf{43.52} & \underline{37.06} & 48.55 & \underline{60.61} & \underline{53.93} & \textbf{75.20} & 54.79 & 63.39 & \textbf{90.63} & 69.68 & 78.78 \\
                            & EDC    & 26.66 & 22.42 & 24.35 & \underline{49.27} & 30.05 & 37.33 & 67.38 & 66.70 & \underline{67.04} & 87.61 & \textbf{90.53} & \textbf{89.05} \\
                            & CodeKG & 24.67 & 34.57 & 28.79 & 37.37 & 35.68 & 36.51 & 45.82 & \underline{69.24} & 55.13 & 71.34 & 80.54 & 75.66 \\
                            & CoMeL (*Ours)  & \textbf{42.63} & \underline{38.94} & \textbf{40.70} & \textbf{65.38} & \textbf{77.30} & \textbf{70.84} & \underline{67.46} & \textbf{80.77} & \textbf{73.52} & \underline{89.67} & \underline{86.72} & \underline{88.17} \\
        \midrule
        \multirow{4}{*}{Mean} & ChatIE & \underline{29.31} & \textbf{39.93} & \underline{33.81} & 43.07 & \underline{54.23} & \underline{48.02} & \textbf{47.24} & 33.9 & 39.47 & \textbf{83.21} & 64.37 & 72.51  \\
                              & EDC & 23.10 & 19.48 & 21.13 & \underline{44.06} & 27.05 & 33.52 & \underline{44.92} & \underline{45.30} & \underline{45.11} & 80.23 & \textbf{81.58} & \textbf{80.90}  \\
                              & CodeKG & 20.00 & 28.17 & 23.39 & 33.33 & 32.22 & 32.77 & 25.49 & 43.68 & 32.04 & 56.04 & 64.20 & 59.83  \\
                              & CoMeL (*Ours) & \textbf{38.34} & \underline{35.07} & \textbf{36.63} & \textbf{62.85} & \textbf{74.57} & \textbf{68.21} & 41.69 & \textbf{53.41} & \textbf{46.77} & \underline{80.78} & \underline{78.29} & \underline{79.51}  \\
        \bottomrule
    \end{tabular}
    \caption{Overall performance of different methods for different dimensions and metrics (all in \%) across the four datasets. The best and second-best results in each setting are highlighted in \textbf{bold} and \underline{underlined}, respectively.}
    \label{tab:2}
\end{table*}

\subsection{Experimental Setup}
\label{dataset}

\paragraph{Dataset}
We used four datasets in the experiments, including three public medical datasets, namely \texttt{ADE} \citep{wu2019renet}, \texttt{CDR} \citep{li2016biocreative}, and \texttt{CMeIE} \citep{guan2020cmeie}, as well as our curated dataset, \texttt{Pediatrics}.
\begin{itemize}
    \item \texttt{ADE} is used to extract a single type of relation regarding adverse drug reactions. We adopted random sampling with a fixed seed to obtain 1,000 test samples from this dataset.
    \item \texttt{CDR} is used for document-level extraction of a single relation type concerning chemical-induced diseases. We used all 500 samples in its test set.
    \item \texttt{CMeIE} consists of 44 types of relations in medicine. Since the original test set is not annotated, we randomly picked 1,000 samples from the validation set for testing. We follow a stratified sampling procedure so that the distribution of relation types in the sampled test set is close to the overall distribution.
    \item \texttt{Pediatrics} is curated from pediatric clinical guidelines and diagnostic and treatment standards, with 16 types of relations. It also contains 1,000 test samples. The detailed construction process is provided in Appendix~\ref{sec:appendix-pediatrics}.
\end{itemize}

\paragraph{Evaluation Metrics}
We evaluate each method's performance for knowledge extraction from multiple dimensions, including \textit{exact match} (EM), \textit{partial match} (PM), \textit{similar match} (SM), and their mean value (Mean).
Within each evaluation dimension, we use \textit{precision} (P), \textit{recall} (R), and \textit{F1-score} (F1) as metrics.
Detailed definitions of these evaluation metrics are provided in Appendix~\ref{sec:appendix-metrics}.

\paragraph{Baselines}
We compare CoMeL with three baseline methods, namely ChatIE \citep{wei2023chatie}, EDC \citep{Zhang2024ExtractDC}, and CodeKG \citep{bi2024codekgc}.
Specifically, ChatIE leverages an LLM to automate KG construction through multi-turn dialogues;
EDC adopts a three-stage framework of extraction, definition, and canonicalization to achieve automated KG construction using LLMs;
CodeKG uses code-style language prompts to guide an LLM in automated KG construction.
To ensure a fair comparison, all competing methods were evaluated using the same base model, DeepSeek-V3 (Version 0324) \citep{liu2024deepseek}.
CoMeL used CoROM-base \citep{Long2022Multi} as the embedding model.
The hyperparameter configurations are detailed in Appendix~\ref{sec:appendix-params}.

\subsection{Overall Performance (RQ1)}
\label{sec:experiment}

The overall performance of each method for all evaluation dimensions and metrics across the four datasets is presented in Table~\ref{tab:2}.

For exact match (EM), which requires a perfect alignment with human-annotated triples, CoMeL achieves competitive performance, ranking among the top-2 performers in 11 out of 12 settings.
On the two datasets with only one type of relation (\texttt{ADE} and \texttt{CDR}), CoMeL's performance is close to or slightly weaker than that of the best baselines.
Nevertheless, CoMeL significantly outperforms all baselines on the two datasets with multiple relation types (\texttt{CMeIE} and \texttt{Pediatrics}).
For partial match, which allows imperfect alignment and partial recognition, CoMeL achieves the best F1-scores on three datasets (\texttt{CMeIE}, \texttt{Pediatrics}, and \texttt{CDR}) while being merely 1.3\% behind the best baseline on \texttt{ADE}.
For similar match (SM), which evaluates the semantic similarity of generated and annotated triples, the results are generally consistent with those for EM, and CoMeL also demonstrates strong performance.
Finally, to mitigate potential biases of any single dimension, we present the average of each metric to confirm the superiority of CoMeL compared to all compared baselines, with an average gain of 5.82\% in F1-Score.

\begin{figure*}[!t]
    \centering
    \includegraphics[width=.48\linewidth]{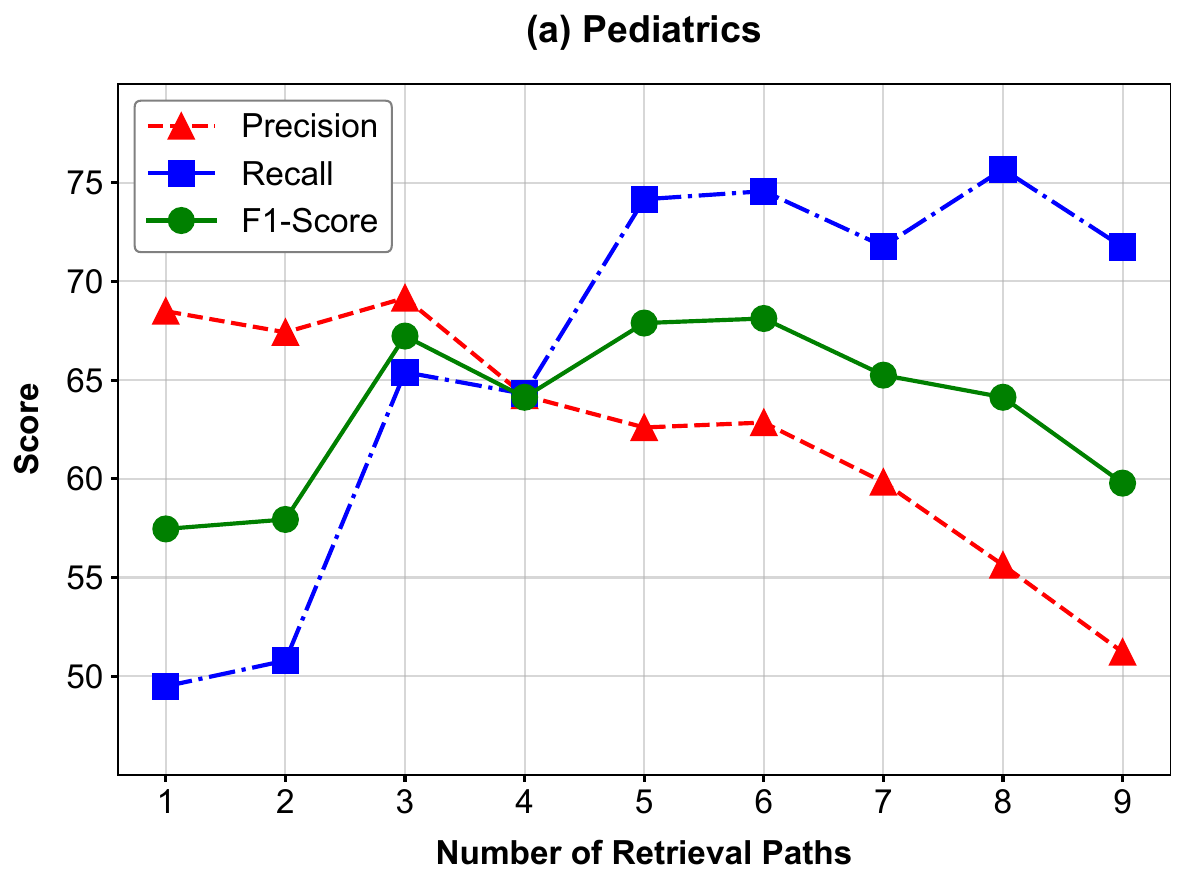}
    \hfill
    \includegraphics[width=.48\linewidth]{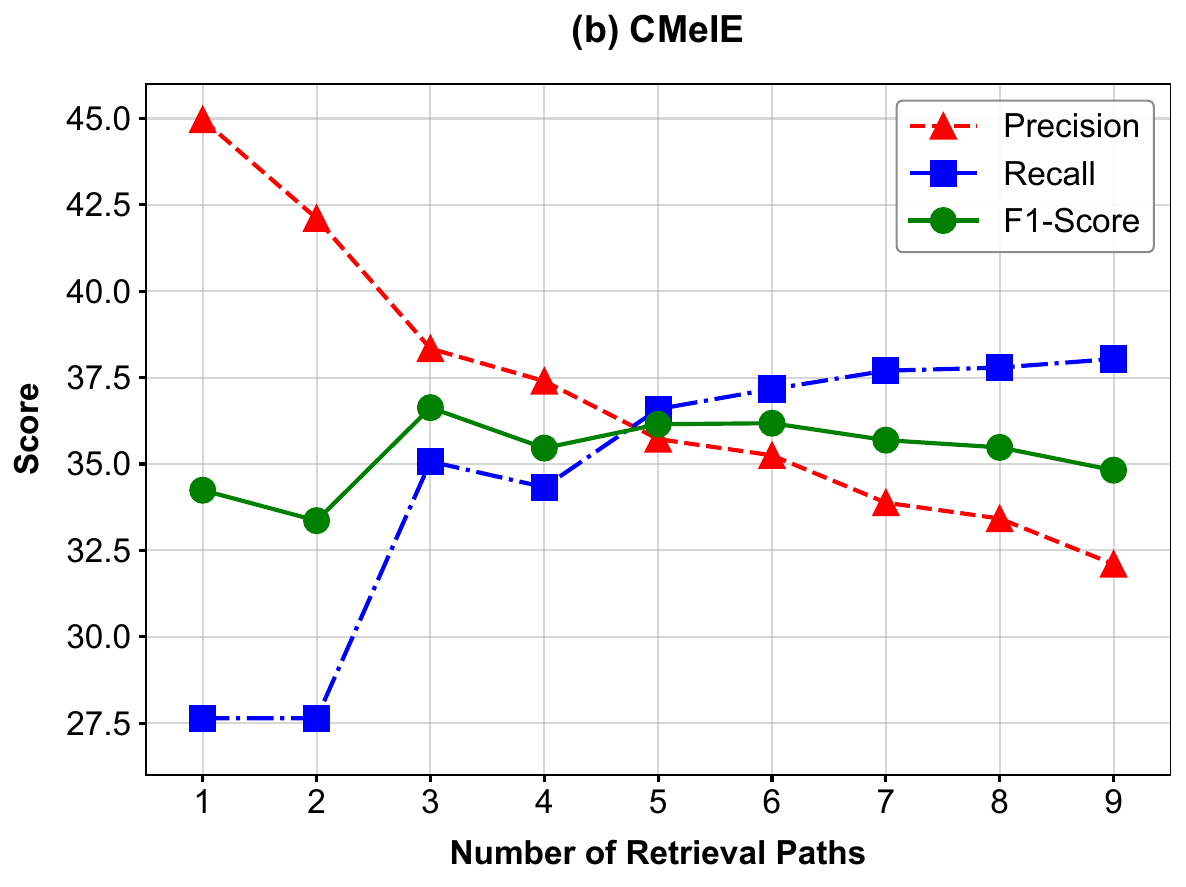}
    \\
    \includegraphics[width=.48\linewidth]{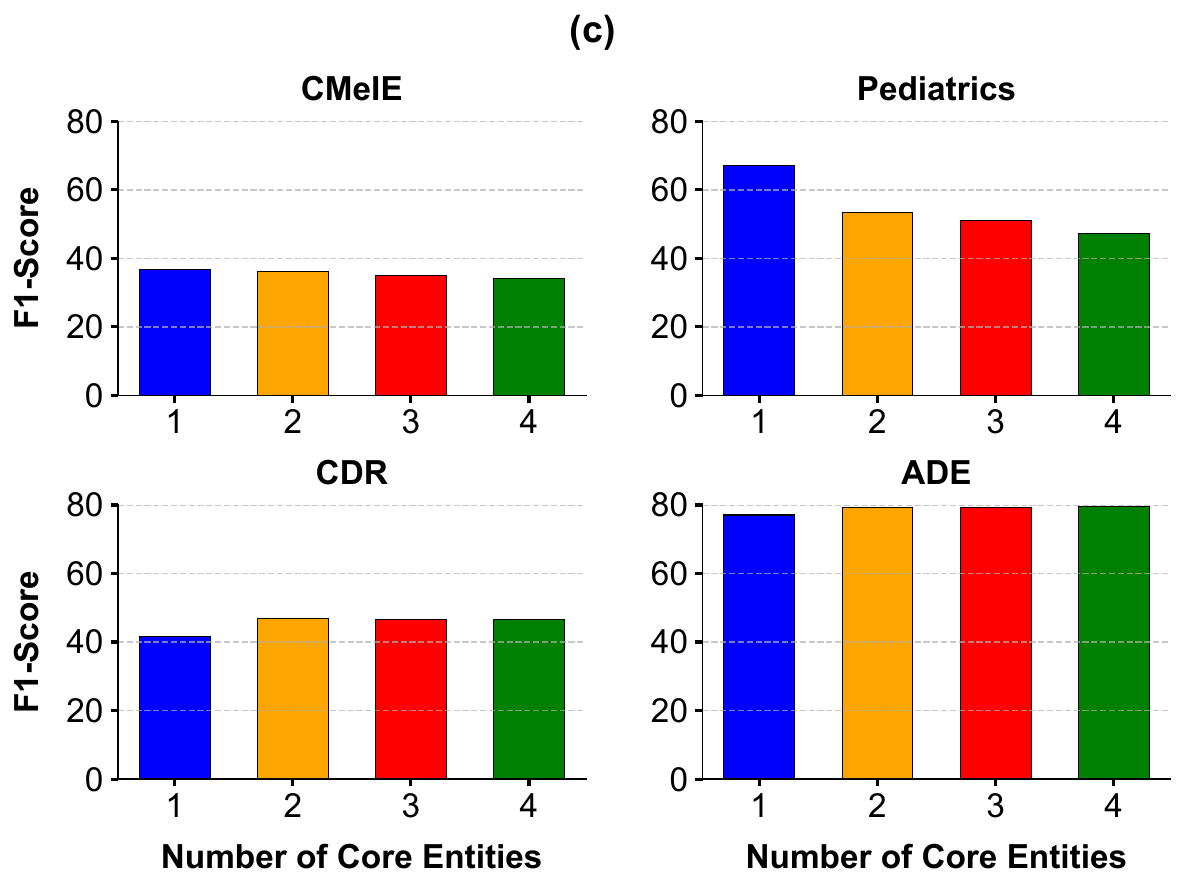}
    \hfill
    \includegraphics[width=.48\linewidth]{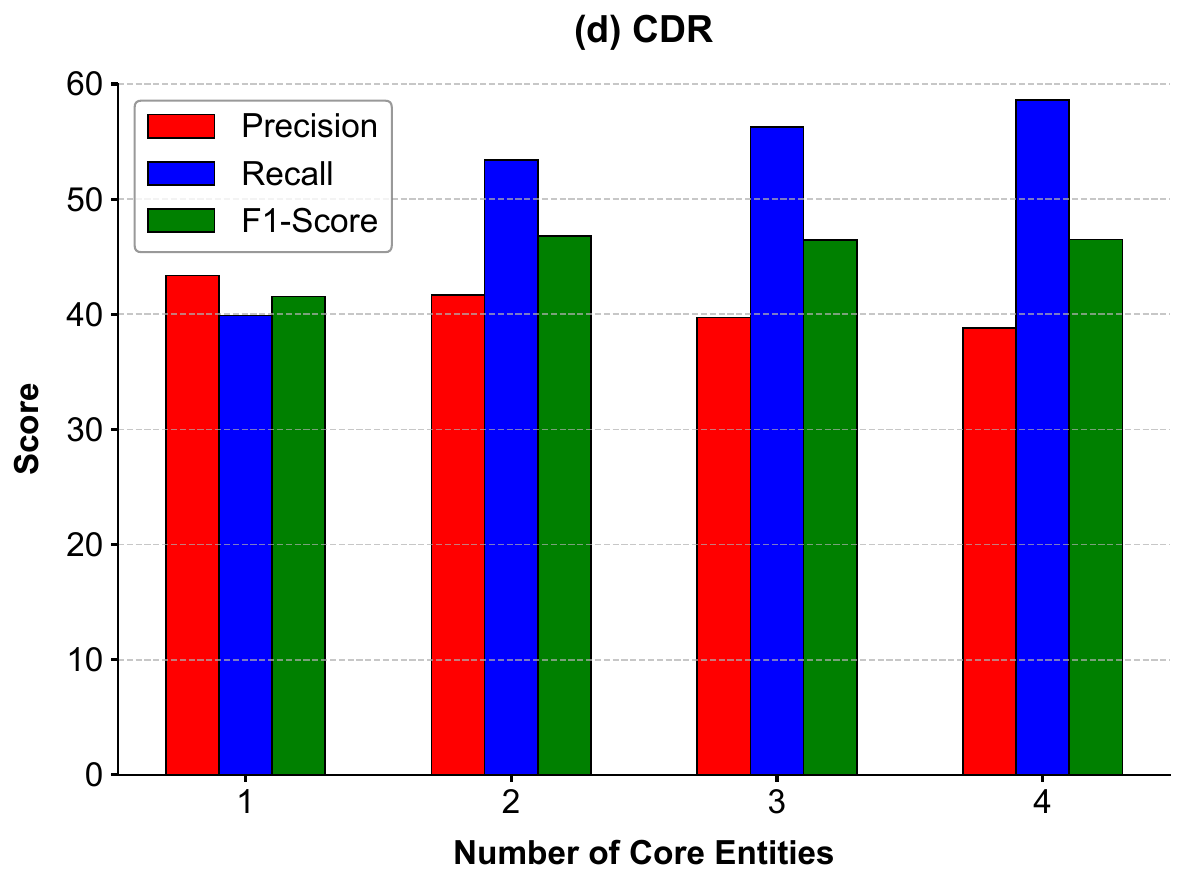}
    \caption{Effects of the number of retrieval paths and core entities in subgraph construction on CoMeL performance. Specifically, (a) and (b) depict the F1-score with varying the number of retrieval paths on Pediatrics and CMeIE, respectively; (c) illustrates the F1-scores across all datasets with varying the number of core entities; (d) shows the precision, recall, and F1-score with varying the number of core entities on CDR.}
    \label{fig:4}
\end{figure*}

Based on the above experimental results, we can draw the following conclusions.
First, CoMeL achieves more pronounced performance improvements on datasets with more complex relations, especially on \texttt{Pediatrics}.
\texttt{Pediatrics} is built on corpora that focus on a particular medical sub-domain and have relatively standard hierarchical structures.
The design of CoMeL can better capture complex relations around a small set of core entities and structured semantic relationships within the text.
Second, for corpora with simple relations, CoMeL yields only marginal performance gains; yet it remains comparable to baselines.
This is because, with only a single relation type, the complexity of knowledge extraction is largely reduced, and the results heavily depend on the capability of the base model.
Third, CoMeL remains relatively stable across various settings.
In contrast, baseline methods typically show significant performance degradation in some settings.

Finally, we also compare the token consumption and runtime of each approach, and the results are provided in Appendix~\ref{sec:appendix-cost} due to space limitations.

\begin{table*}[t]
    \centering
    \footnotesize
    \setlength{\tabcolsep}{5pt}
    \renewcommand{\arraystretch}{1.05}
    \begin{tabular}{ccccccccccccc}
        \toprule
        \multirow{2}{*}{Variant} & \multicolumn{3}{c}{CMeIE} & \multicolumn{3}{c}{Pediatrics} & \multicolumn{3}{c}{CDR} & \multicolumn{3}{c}{ADE} \\
        \cmidrule(lr){2-4} \cmidrule(lr){5-7} \cmidrule(lr){8-10} \cmidrule(lr){11-13}
        & P & R & F1 & P & R & F1 & P & R & F1 & P & R & F1  \\
        \midrule
        w/o evaluation         & 34.22 & \textbf{36.71} & 35.42 & 46.16 & \textbf{76.93} & 57.70 & 32.38 & \textbf{59.53} & 41.61 & 51.17 & \textbf{85.54} & 63.20 \\
        After 1st stage        & 36.86 & 35.69 & 36.27 & 51.01 & 74.87 & 60.68 & 32.38 & \textbf{59.53} & 41.61 & 51.17 & \textbf{85.54} & 63.20 \\
        After 2nd stage        & 38.23 & 35.24 & 36.50 & 59.05 & 74.69 & 65.84 & 37.27 & 55.54 & 44.50 & 58.81 & 81.73 & 68.13 \\
        After 3rd stage (Full) & \textbf{38.34} & 35.07 & \textbf{36.63} & \textbf{62.85} & 74.57 & \textbf{68.21} & \textbf{41.69} & 53.41 & \textbf{46.77} & \textbf{80.78} & 78.29 & \textbf{79.51} \\
        \bottomrule
    \end{tabular}
    \caption{Performance of CoMeL variants with different stages of evaluation used. Here, ``w/o evaluation'' indicates the total evaluation module is removed; ``after 1st stage'' means only the ambiguous relation disambiguation is performed; ``after 2nd stage'' means the ambiguous relation disambiguation and semantic consistency validation are performed; and ``after 3rd stage'' means all three evaluation steps are performed, i.e., the full CoMeL framework.}
    \label{tab:5}
\end{table*}

\begin{table*}[t]
    \centering
    \footnotesize
    \setlength{\tabcolsep}{4.5pt}
    \renewcommand{\arraystretch}{1.05}
    \begin{tabular}{ccccccccccccc}
        \toprule
        \multirow{2}{*}{Method} & \multicolumn{3}{c}{CMeIE} & \multicolumn{3}{c}{Pediatrics} & \multicolumn{3}{c}{CDR} & \multicolumn{3}{c}{ADE} \\
        \cmidrule(lr){2-4} \cmidrule(lr){5-7} \cmidrule(lr){8-10} \cmidrule(lr){11-13}
        & P & R & F1 & P & R & F1 & P & R & F1 & P & R & F1  \\
        \midrule
        Qwen-Plus         & 20.44 & 32.03 & 24.93 & 27.03 & 43.74 & 33.41 & 46.50 & 44.28 & 45.33 & 64.55 & 60.68 & 62.63 \\
        Qwen-Plus + CoMeL & 42.46 & 33.66 & 36.92 & 54.47 & 46.01 & 49.89 & 43.36 & 38.63 & 40.86 & 82.10 & 64.70 & 72.35 \\
        \midrule
        DeepSeek-V3         & 21.89 & 36.84 & 27.47 & 29.51 & 22.49 & 23.01 & 50.85 & 36.16 & 42.12 & 64.26 & 61.06 & 62.58 \\
        DeepSeek-V3 + CoMeL & 38.34 & 35.07 & 36.63 & 62.85 & 74.57 & 68.21 & 41.69 & 53.41 & 46.77 & 80.78 & 78.29 & 79.51 \\
        \midrule
        GLM-4-Air         & 10.14 & 16.79 & 12.65 & 18.09 & 24.88 & 20.94 & 33.83 & 35.63 & 34.70 & 44.17 & 42.84 & 43.46 \\
        GLM-4-Air + CoMeL & 31.23 & 25.53 & 28.09 & 50.86 & 38.05 & 43.53 & 40.58 & 34.28 & 36.24 & 65.30 & 49.26 & 56.16 \\
        \bottomrule
    \end{tabular}
    \caption{Results for generalizability tests on the four datasets across three LLMs.}
    \label{tab:4}
\end{table*}

\subsection{Ablation Study (RQ2)}

First, we evaluate the impact of the number of subgraph path expansions and the number of core entities in subgraph construction.
As shown in Figures \ref{fig:4}(a) \& (b), the recall of CoMeL increases with the number of subgraph path expansions, while the precision generally decreases.
Accordingly, the F1-score initially increases and then decreases.
This indicates a desirable trade-off between both scores to achieve the optimal F1-score.
Then, Figures \ref{fig:4}(c) \& (d) show that the number of core entities also significantly impacts the performance of CoMeL.
The recall, precision, and F1-score exhibit the same trend as that observed by varying the number of subgraph path expansions.
Increasing either parameter can expand the knowledge retrieval space of LLMs in medical texts, thereby significantly improving recall.
Meanwhile, this inevitably causes a sharp degradation in precision due to 1) a substantial increase in noise entities introduced by over-expansion and 2) a limited understanding of LLMs regarding complex medical semantics, leading to erroneous path-based answer generation.
Accordingly, we choose dataset-specific default values for both parameters.

\begin{figure}[t]
    \centering
    \includegraphics[width=.98\linewidth]{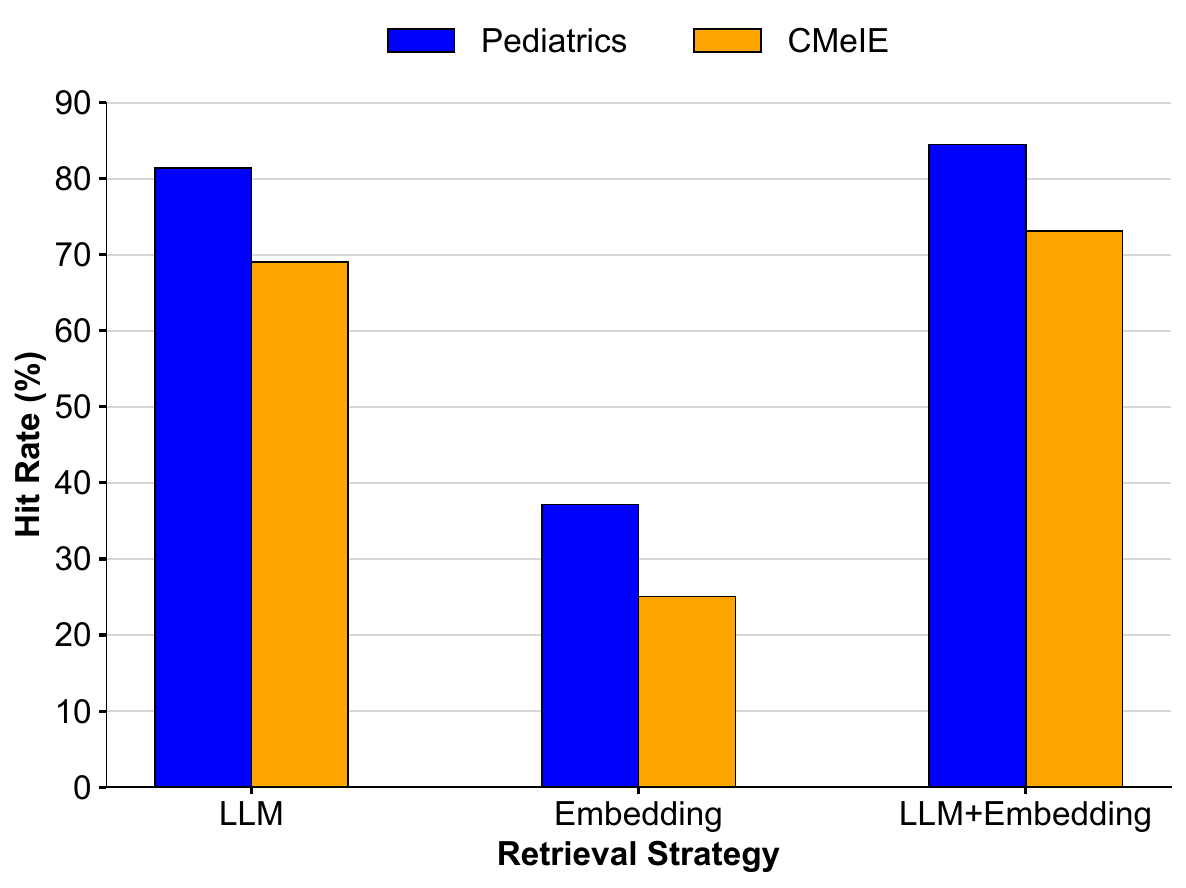}
    \caption{Hit rates for different retrieval strategies.}
    \label{fig:9}
\end{figure}

As shown in Figure \ref{fig:9}, we compare the hit rates (i.e., the percentage of correctly retrieved relations around core entities) of different subgraph path retrieval strategies on \texttt{Pediatrics} and \texttt{CMeIE}.
The results demonstrate that, compared with embedding-based retrieval, LLMs are able to more accurately identify the potential relations corresponding to core entities, owing to their semantic understanding capabilities.
However, LLMs can still miss some relations.
By integrating LLMs with embedding models, the retrieval performance can be further improved.

We further investigate the contribution of each stage within the evaluation framework to the overall performance of CoMeL.
The experimental results under different evaluation configurations are presented in Table \ref{tab:5}.
For the single-relation datasets, namely \texttt{CDR} and \texttt{ADE}, where no relation ambiguity needs to be resolved, the first-stage evaluation yields no performance difference compared to the non-evaluation setting.
In contrast, both the second- and third-stage evaluations bring notable improvements over their immediate predecessors, thereby validating the effectiveness of the proposed evaluation framework.
For multi-relation datasets, the three-stage evaluation consistently delivers noticeable performance gains, with the most substantial improvement observed on \texttt{Pediatrics}.

A closer examination across evaluation metrics reveals that the evaluation module primarily contributes to enhancing precision, while recall exhibits a certain degree of decline.
This phenomenon is in line with its design objective: the three-stage evaluation is intended to identify and filter out erroneous triples generated during subgraph construction, i.e., to reduce false positives.
In an ideal scenario, if the evaluation process could precisely remove all false positives without affecting any true positives, precision would be significantly improved while recall remained unchanged.
In practice, however, LLMs inevitably misclassify some true positives as erroneous and consequently remove them, leading to drops in recall.

\subsection{Generalizability Test (RQ3)}

To further validate the effectiveness of CoMeL, we conducted generalization tests by integrating it with three different LLMs across all four datasets.
The detailed results are presented in Table~\ref{tab:4}.
CoMeL yields significantly better results than direct prompting when used with Qwen-Plus \citep{team2024Qwen2}, DeepSeek-V3, and GLM-4-Air \citep{GLM2024chatGLM}, leading to notable performance gains in 11 out of 12 settings.
On average, a 13.49\% gain over the base model is observed.

Finally, a detailed case analysis for CoMeL, along with the prompt templates used, is provided in Appendix~\ref{sec:appendix-case} due to space limitations.

\section{Conclusion}
\label{sec:conclusion}

In this work, we introduce CoMeL, a training-free framework that combines the semantic capabilities of large language models (LLMs) with core entity-guided dynamic subgraph expansion to automate medical knowledge extraction and verification.
CoMeL iteratively expands nodes in a core entity-centric manner via multi-path relation retrieval and employs a three-stage evaluation framework, including ambiguous relation disambiguation, semantic consistency checking, and entity type validation, to improve factual reliability. It also jointly leverages LLMs and clustering to fuse extracted knowledge. Results on three public medical datasets and a curated pediatric dataset show that CoMeL outperforms baselines by 5.82\% in F1-score, demonstrating its effectiveness for medical knowledge extraction.

\section*{Limitations}
Our framework still suffers from two primary limitations.
First, it requires the manual specification of two critical hyperparameters: the number of core entities and the number of subgraph path expansions.
Increasing these parameter values expands the scope of knowledge retrieval but also increases the risk of introducing erroneous knowledge; conversely, decreasing them reduces the risk of error but constricts the search space, potentially leading to the omission of relevant knowledge.
Second, the three-stage evaluation framework does not yet fully guarantee the correctness of the extracted knowledge, as its reliability depends primarily on the LLM's semantic comprehension capabilities.

\section*{Ethical Considerations}
This study uses publicly available textual corpora that have been preprocessed to suppress identifiable patient data.
The generated knowledge graphs may inherit biases and errors from medical text or introduce new biases and errors during the construction process, so all outputs are for research purposes only, not for clinical advice, and require expert validation before any real-world use.

\bibliography{refs}

\appendix
\input{appendix}

\end{document}

%% file: appendix.tex
\section{Extended Related Work}
\label{sec:appendix-survey}

With recent advances in KGs and LLMs, they have been widely applied across diverse domains \citep{cui2025review}.
In intelligent manufacturing, \citet{fan2025metalmind} proposed a synergistic mechanism between KGs and LLMs to support adaptive skill enhancement in manufacturing scenarios.
In recommendation systems, several studies have considered enhancing model performance by incorporating KGs.
For example, \citet{XIE2025132283} and \citet{ZHOU2025114737} used graph learning and contextual KGs to improve the recommendation capabilities and conversational interactions of recommender systems. 
Furthermore, in fault diagnosis, \citet{miao2025graph} employed a KG-based retrieval-augmented generation (RAG) approach to improve the accuracy and interpretability of fault diagnosis for high-speed trains.
Similarly, \citet{shen2025adaptive} leveraged KGs to trace causal inference paths, providing interpretable fault analysis.
To address the challenges of insufficient fault tolerance and limited generalization ability that LLMs face in real-world settings, \citet{GAO2026132027} proposed a knowledge graph and LLM collaborative framework, termed KG‑LLM, which enables accurate, interpretable, and traceable industrial fault diagnosis under noisy, multi‑source heterogeneous input conditions.
Building on this, \citet{FAN2026104246} presented AirfoilAgent, an LLM‑based multi‑agent collaborative framework for airfoil aerodynamic optimization.
This framework deeply integrates the complete optimization pipeline with aerodynamic domain expertise, facilitating intelligent task planning and knowledge‑guided decision‑making.
In addition, \citet{chen2025large} proposed AgentAD, a multi‑agent LLM‑based framework that can automatically generate efficient algorithms for earth observation satellite scheduling.
It directly translates natural language problem descriptions into executable algorithm code, substantially lowering the barrier to manual algorithm design.

Their application is particularly significant in the medical domain.
\citet{deng2025medka} proposed the MedKA framework, which integrates KGs into the fine-tuning process of medical LLMs to enhance the reliability and accuracy of medical AI systems.
\citet{song2025graph} constructed a facial phenotypic KG to improve the ability of LLMs to answer questions related to rare genetic diseases.
\citet{Zhao2024} utilized graph learning techniques to enhance the interpretability of models for Parkinson's disease diagnosis.
\citet{zhao2025kgdb} integrated KGs with drug background data to improve the accuracy of drug-drug interaction predictions. 

\section{Analysis of Core Entity Ranking}
\label{sec:appendix-weight-analysis}

The subgraph path expansion count for each core entity is determined by a weighted aggregation of the three metrics in Section~\ref{CEDSC}, with weights $\alpha_1, \alpha_2, \alpha_3$ assigned according to their respective importance.
The characteristics of core entity weights are summarized in Tables \ref{tab:6} and \ref{tab:7}.

\begin{table}[t]
    \centering
    \footnotesize
    \renewcommand{\arraystretch}{1.2}
    \begin{tabular}{ccccc}
        \toprule
        \multirow{2}{*}{Metric} & \multicolumn{4}{c}{Same Score Rate (\%)}  \\
        \cmidrule(lr){2-5}
        & CDR & ADE & CMeIE & Pediatrics \\
        \midrule
        $S_{\text{llm}}^{\text{ce}}$ & 1.01  & 42.40 & 35.37 & 1.20  \\
        $S_{\text{pos}}^{\text{ce}}$ & 1.21  & 43.00 & 35.47 & 1.20  \\
        $S_{\text{fre}}^{\text{ce}}$ & 10.08 & 95.80 & 71.54 & 41.40 \\
        \bottomrule
    \end{tabular}
    \caption{Characteristics of core entity weights. The ``Same Score Rate'' is defined as the proportion of instances where all core entities within a given set receive identical scores from a particular metric, in which case that metric effectively loses its discriminative power.}
    \label{tab:6}
\end{table}

\begin{table}[t]
    \centering
    \footnotesize
    \renewcommand{\arraystretch}{1.2}
    \begin{tabular}{ccccc}
        \toprule
        Measure & CDR & ADE & CMeIE & Pediatrics \\
        \midrule
        Same Sort & 52.42 & 79.00 & 90.48 & 60.40 \\
        LLM Var.  & 2.02  & 4.79  & 2.77  & 1.74  \\
        Pos.~Var. & 1.18  & 10.10 & 3.30  & 2.35  \\
        \bottomrule
    \end{tabular}
    \caption{Statistics of LLM and Position evaluation results. The ``Same Sort'' refers to the percentage of identical rankings between the core entity sets produced by the LLM and those derived from positional scores; the ''LLM Var.'' and ``Pos.~Var.'' denote the variance of the respective scores when the ranking results are inconsistent (i.e., when the two rankings do not match).}
    \label{tab:7}
\end{table}

Based on these results, the weight assignment rationale can be broadly derived as follows.
First, the ranking results for core entities generated by the LLM are largely consistent with those based on positional information in most cases (for instance, on the CMeIE dataset, the proportion of identical rankings reaches 90.48\%).
In terms of variance across multiple ranking rounds, the former consistently exhibits higher stability.
To ensure the reliability of the core entity ranking obtained in each run, we assign a relatively high weight to semantic saliency ($\alpha_1 = 0.45$); meanwhile, a lower weight is allocated to the position score ($\alpha_3 = 0.2$) to mitigate the potential large fluctuations it may introduce.
Second, a higher frequency of core entity occurrence in the text generally indicates a broader distribution across multiple sentences, suggesting potential associations with more semantic relations.
However, in real-world medical texts, the majority of core entities appear only once (for example, on the ADE dataset, cases where core entities share identical frequency account for as high as 95.80\%).
To maintain a stable positive gain in the final ranking outcome even when frequency values fluctuate, we assign the frequency weight as the second-highest ($\alpha_2 = 0.35$).

\begin{algorithm*}[!t]
    \footnotesize
    \caption{Subgraph Construction}
    \label{alg:subgraph}
    \begin{algorithmic}[1]
    \Require Original text $T$, schema $\mathcal{S}$, max expansion count $RN_{\max}$
    \Ensure Subgraph $\mathcal{G}$
    \State Initialize the subgraph $\mathcal{G} \gets \emptyset$
    \State Preprocess $T$ via hierarchical segmentation
    \State Extract the set of core entities $\mathcal{C} \gets \{c_1, \dots, c_n\}$ using LLM structured prompting
    \State $S_{\max} \gets 0$    
    \For{\textbf{each} $c_i \in \mathcal{C}$}
        \State Compute $RN_{\text{ce}}(i)$ according to Eq.~\eqref{eq8}
        \State Update $S_{\max} \gets \max(S_{\max}, S_{\text{final}}^{\text{ce}}(i))$
    \EndFor
    \For{\textbf{each} $c_i \in \mathcal{C}$}
        \State $EP_{\text{LLM}} \gets \text{LLM}(T, \lceil RN_{\text{ce}}(i) \rceil, \mathcal{S})$
        \State $EP_{\text{EM}} \gets \text{EM}(T, \lfloor RN_{\text{ce}}(i) \rfloor, \mathcal{S})$
        \State $EP_{ce}(i) \gets EP_{\text{LLM}} \cup EP_{\text{EM}}$
        \For{\textbf{each} $r_j \in EP_{ce}(i)$}
            \State $Q \gets \text{GenerateQuestion}(c_i, r_j)$
            \State $\textit{Tails} \gets \text{LLM}(Q, T)$
            \For{\textbf{each} $t$ \textbf{in} $\textit{Tails}$}
                \State $\mathcal{G} \gets \mathcal{G} \cup \{(c_i, r_j, t)\}$
            \EndFor
        \EndFor
    \EndFor
    \State \Return $\mathcal{G}$
\end{algorithmic}
\end{algorithm*}

\begin{algorithm*}[!t]
    \footnotesize
    \caption{Three-Stage Evaluation}
    \label{alg:three_stage}
    \begin{algorithmic}[1]
        \Require Candidate triples $\text{Tri}_{\text{cand}}$, original text $T$, schema $\mathcal{S}$
        \Ensure Verified triples $\text{Tri}_{\text{verified}}$
        \State $\text{Tri}_{\text{disamb}} \gets \emptyset$  \Comment{Stage 1: Ambiguous Relation Disambiguation}
        \For{\textbf{each} entity pair $(h,t) \in \text{Tri}_{\text{cand}}$}
            \If{there exists any conflicting relation $R_{\text{conflict}} \subseteq \mathcal{S}$ for $(h,t)$}
                \State $r^* \gets \text{LLM}_{\text{reasoning}}(T, h, t, R_{\text{conflict}})$
                \State Add $(h, r^*, t)$ to $\text{Tri}_{\text{disamb}}$
            \Else
                \State Retain the original triples for $(h,t)$
            \EndIf
        \EndFor
        \State $\text{Tri}_{\text{sem}} \gets \emptyset$  \Comment{Stage 2: Semantic Consistency Validation}
        \For{\textbf{each} triple $(h,r,o) \in \text{Tri}_{\text{disamb}}$}
            \If{$\text{LLM}_{\text{validate}}(T, \text{GenerateStatement}(h,r,o)) = \text{True}$}
                \State Add $(h,r,o)$ to $\text{Tri}_{\text{sem}}$
            \EndIf
        \EndFor
        \State $\text{Tri}_{\text{verified}} \gets \emptyset$  \Comment{Stage 3: Entity Type Verification}
        \For{\textbf{each} triple $(h,r,o) \in \text{Tri}_{\text{sem}}$}
            \State $(type_h, type_o) \gets \mathcal{S}.\text{expected\_types}(r)$
            \State $\hat{type}_h \gets \text{LLM}_{\text{infer\_type}}(T, h)$
            \State $\hat{type}_o \gets \text{LLM}_{\text{infer\_type}}(T, o)$
            \If{$(\hat{type}_h = type_h) \land (\hat{type}_o = type_o)$}
                \State Add $(h,r,o)$ to $\text{Tri}_{\text{verified}}$
            \EndIf
        \EndFor
        \State \Return $\text{Tri}_{\text{verified}}$
    \end{algorithmic}
\end{algorithm*}

\begin{algorithm*}[!t]
    \footnotesize
    \caption{Knowledge Fusion}
    \label{alg:knowledge_fusion}
    \begin{algorithmic}[1]
        \Require Entity set $E$, medical lexicon $D$, original text $T$
        \Ensure Fused knowledge graph $\mathcal G$
        \State Initialize the set of synonym sets $S \gets \emptyset$
        \For{each $e \in E$}
            \State $synonyms \gets \text{Retrieve}(e, D)$
            \State $S.\text{add}(e \cup \{ s \in E \mid s \in synonyms\})$
        \EndFor
        \For{each $s_i \in S$}
            \State $freq \gets \text{CountOccurrences}(s_i, T)$
            \State $cand \gets \{ e \in s_i \mid freq(e) = \max_{e' \in s_i} freq(e') \}$
            \If{$|cand| > 1$}
                \State $rep_i \gets \text{LLM.select}(cand)$
            \Else
                \State Select the one with the largest occurrences in $cand$ as $rep_i$
            \EndIf
        \EndFor
        \State $V \gets \{ \text{EM.embed}(rep_i) \mid \forall s_i \in S \}$
        \State $C \gets \text{Cluster}(\{rep_i\}, V)$
        \For{each cluster $c_j \in C$}
            \If{$\text{LLM.validate}(c_j) = \text{synonymous}$}
                \State $canonical \gets \text{SelectRepresentative}(c_j)$
                \State $\text{MapAll}(c_j, canonical)$
            \EndIf
        \EndFor
        \State Rebuild the graph $\mathcal G$ after fusion
        \State \Return $\mathcal G$
    \end{algorithmic}
\end{algorithm*}

\section{Algorithms}
\label{sec:appendix-alg1}
\label{sec:appendix-alg2}
\label{sec:appendix-alg3}

Algorithms~\ref{alg:subgraph}--\ref{alg:knowledge_fusion} detail the procedures for subgraph construction, progressive three-stage evaluation, and knowledge fusion in the CoMeL framework, respectively.

\section{Pediatrics Dataset Construction}
\label{sec:appendix-pediatrics}

\texttt{Pediatrics} is constructed based on two categories of medical literature: (1) pediatric clinical guidelines, primarily selected from clinical practice guidelines issued by the Pediatrics Branch of the Chinese Medical Association, covering sub-specialties such as respiratory, digestive, neurological, and hematological pediatrics; and (2) pediatric diagnostic and treatment standards, mainly derived from the standard diagnostic and therapeutic protocols for common pediatric diseases published by the National Health Commission.

In the text preprocessing phase, the documents are hierarchically and structurally segmented using third-level headings as the minimum segmentation unit.
It is worth noting that the segmentation process does not simply truncate the text sequentially, but rather dynamically combines segments based on the semantic associations among heading levels.
Specifically, if independent textual content exists between a first-level and a second-level heading, the two are merged into a single semantic unit; if not, the combination proceeds downwards until the specific content under the third-level heading is reached.
This hierarchical segmentation strategy offers two advantages: on the one hand, it effectively controls the length of input text to fit the context window constraints of large language models; on the other hand, it preserves the hierarchical heading structure, thereby maintaining the granularity of information in the original text to the greatest extent possible.

In the knowledge extraction stage, we design CoT prompting instructions that require the model to complete the following subtasks step by step: (1) identify all pediatric medical entities in the text, covering 13 predefined entity types, including diseases, symptoms, examinations, drugs, and treatment modalities; (2) determine whether predefined relations exist between entity pairs, with a total of 16 relation types (e.g., ``treats'', ``diagnoses'', ``complicates'', etc.); and (3) output all resulting triples in the format of (head entity, relation, tail entity), with JSON structural constraints imposed to ensure output format compliance.
For each text block, the LLM is invoked via API calls independently with the temperature parameter set to 0.1 to reduce generation randomness, thereby obtaining the initial set of triples.

To ensure data quality, we employ a manual post-processing mechanism to refine the automatically extracted results.
The refinement is conducted jointly by two master's-level researchers with interdisciplinary backgrounds in pediatrics and computer science. 
The specific workflow is as follows:
\begin{itemize}
    \item \textbf{Deletion Phase:} Each triple extracted by the LLM is reviewed on a case-by-case basis. If any entity in the triple does not appear in the original text, or if the relation expression is clearly inconsistent with the original semantic context (e.g., mislabeling ``prevention'' as ``treatment''), the triple is directly removed.
    \item \textbf{Supplementation Phase:} The original text block is re‑examined in its entirety to identify valid triples missed by the LLM, which are then supplemented in a unified format.
    \item \textbf{Disagreement Resolution:} In cases where the two reviewers disagree on the validity of a particular triple, the original literature is re‑consulted, and a discussion is conducted. To ensure annotation accuracy, the triple is retained only when consensus is reached; otherwise, it is discarded.
\end{itemize}

\begin{figure*}[!t]
    \centering
    \includegraphics[width=.85\linewidth]{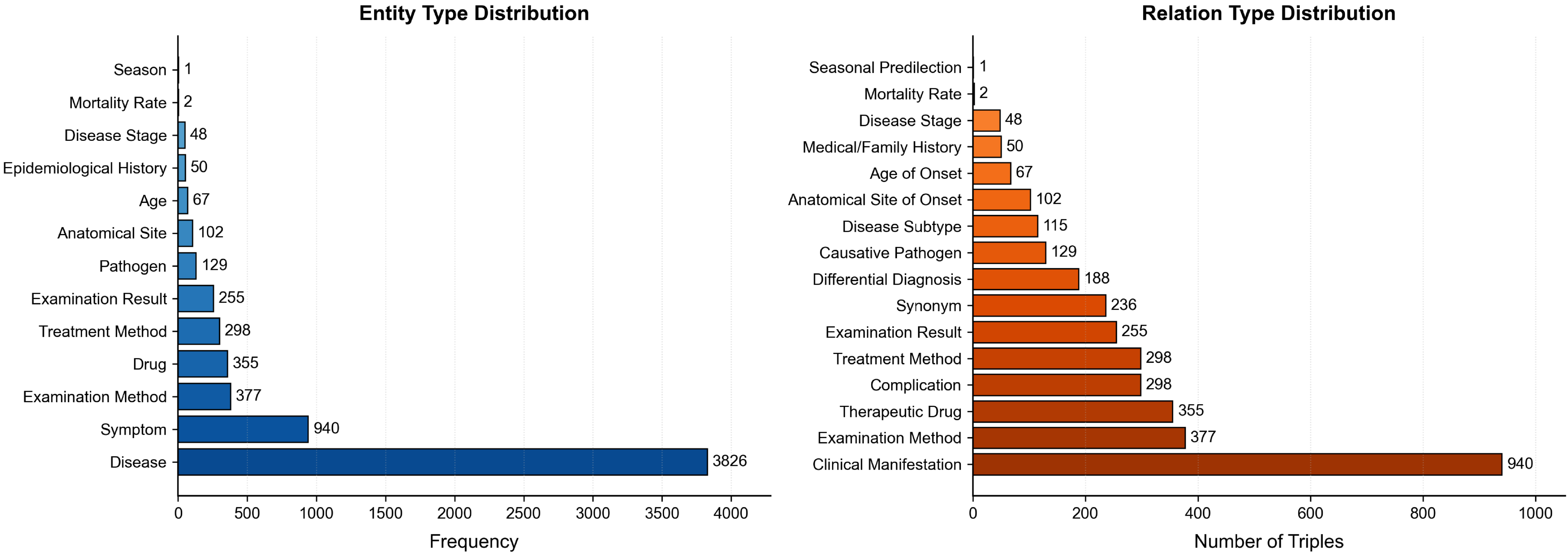}
    \caption{Statistics of relation and entity distributions in the Pediatrics dataset.}
    \label{fig:10}
\end{figure*}

The detailed statistics of the Pediatrics dataset are illustrated in Figure \ref{fig:10}.
The dataset comprises a total of 3,461 triples.
At the entity level, 13 entity types are identified, among which ``Disease'' exhibits the highest frequency (3,826 occurrences), followed by ``Symptom'' (940) and ``Examination Method'' (377).
The remaining entity types (e.g., ``Pathogen", ``Drug'', ``Anatomical Site'') range from 1 to 355 occurrences, collectively displaying a long‑tail distribution.
At the relation level, 16 relation types are involved, with ``Clinical Manifestation'' (940 triples), ``Examination Method'' (377), and ``Therapeutic Drug'' (355) constituting the predominant relations, while the counts of the other relation types range from 1 to 298.

\begin{table*}[t]
    \centering
    \footnotesize
    \renewcommand{\arraystretch}{1.05}
    \begin{tabular}{ccccccccccccc}
        \toprule
        \multirow{2}{*}{Method} & \multicolumn{3}{c}{CMeIE} & \multicolumn{3}{c}{Pediatrics} & \multicolumn{3}{c}{CDR} & \multicolumn{3}{c}{ADE} \\
        \cmidrule(lr){2-4} \cmidrule(lr){5-7} \cmidrule(lr){8-10} \cmidrule(lr){11-13}
        & $0.95$ & $0.96$ & $0.97$ & $0.95$ & $0.96$ & $0.97$ & $0.95$ & $0.96$ & $0.97$ & $0.95$ & $0.96$ & $0.97$ \\
        \midrule
        ChatIE & 39.73 & 37.06 & 34.41 & 57.12 & 53.93 & 49.90 & 71.96 & 63.39 & 51.05 & 82.99 & 78.78 & 74.21 \\
        EDC    & 26.15 & 24.35 & 22.62 & 39.75 & 37.33 & 34.82 & 73.54 & 67.04 & 58.13 & 91.77 & 89.05 & 85.96 \\
        CodeKG & 30.93 & 28.79 & 26.40 & 39.37 & 36.51 & 33.30 & 65.36 & 55.13 & 41.43 & 82.86 & 75.66 & 68.27 \\
        CoMeL  & 43.23 & 40.70 & 38.23 & 72.60 & 70.84 & 69.20 & 82.72 & 73.52 & 59.66 & 90.20 & 88.17 & 84.73 \\
        \bottomrule
    \end{tabular}
    \caption{F1-scores for similar match with different thresholds $\tau = 0.95, 0.96, 0.97$.}
    \label{tab:10}
\end{table*}

\section{Evaluation Metrics}
\label{sec:appendix-metrics}

We evaluate each method's performance from the following four dimensions:
\begin{itemize}
    \item \textbf{Exact Match (EM):} A generated triple is considered correct only if it exactly matches the annotated triple in content and entity types; in any other case, it is marked as incorrect.
    \item \textbf{Partial Match (PM):} A generated triple is deemed correct if its relation type exactly matches the annotated triple, its entities contain those in the factual triple, and all entity types remain consistent; otherwise, it is marked as incorrect.
    \item \textbf{Similar Match (SM):} The cosine similarity between the generated and annotated triples is computed using an embedding model. A generated triple is considered correct if its cosine similarity to any annotated triple is above a threshold $\tau$.
    \item \textbf{Mean Value (Mean):} The average of the three evaluation metrics (EM, PM, SM) is calculated to mitigate potential biases from any single evaluation dimension.
\end{itemize}

Within each evaluation dimension, we use \textit{precision} (P), \textit{recall} (R), and \textit{F1-score} (F1) as metrics to assess all methods.
Precision represents the proportion of true positive examples among all samples predicted as positive by the model and is calculated as
\begin{equation}\label{9}
    \text{Precision} = \frac{TP}{TP + FP},
\end{equation}
where $TP$ denotes true positives (i.e., samples that are positive and correctly predicted as positive), and $FP$ denotes false positives (i.e., samples that are negative but incorrectly predicted as positive).
Recall measures the proportion of actual positive examples that are correctly identified by the model and is calculated as
\begin{equation}
    \text{Recall} = \frac{TP}{TP + FN}, \label{10}
\end{equation}
where $FN$ denotes false negatives (i.e., samples that are positive but are incorrectly predicted as negative).
F1-Score represents the harmonic mean of precision and recall and is calculated as
\begin{equation}
    \text{F1-Score} = 2 \times \frac{\text{Precision} \times \text{Recall}}{\text{Precision} + \text{Recall}}. \label{11}
\end{equation}
    
For a similar match, to evaluate the impact of different thresholds on the results, we set the threshold $\tau$ to 0.95, 0.96, and 0.97, respectively, and the results are presented in Table~\ref{tab:10}.
Although the choice of threshold directly affects the specific scores, the relative performance ranking among different methods remains generally consistent.
This indicates that the variation of the threshold essentially reflects the stringency of the evaluation criterion: a higher threshold may incorrectly reject semantically correct triples whose surface forms do not exactly match the standard triples, whereas a lower threshold may erroneously accept semantically incorrect triples.
To strike a balance between these two extremes, we compared the evaluation outcomes, supplemented by manual verification, and set $\tau = 0.96$ by default.

\section{Model Configuration}
\label{sec:appendix-params}

The \textit{temperature} was set to 0.
This parameter governs the stochasticity of model-generated text, with higher values (range: [0,2)) increasing output diversity and lower values promoting determinism. A temperature of 0 was selected to minimize randomness in knowledge extraction.
The \textit{Top\_p} value was set to 0.8.
As an alternative diversity control mechanism via nucleus sampling (range: (0,1.0]), higher top\_p values broaden lexical variation.
Following official recommendations to avoid adjusting both diversity parameters concurrently, top\_p remained unmodified, given our explicit temperature setting.
The \textit{Top\_k} value was set to 50.
This parameter constrains the candidate token pool during generation, limiting random selection to the top 50 highest-probability tokens per step.
Larger top\_k values enhance output variability, while smaller values increase predictability.
The \textit{Max\_tokens} was set to 2048.
While this parameter does not inherently affect generation quality, it terminates the output when the specified token limit is reached, potentially truncating responses.
This threshold accommodates the extended textual outputs typical of knowledge extraction tasks.

\section{Efficiency Analysis}
\label{sec:appendix-cost}

To evaluate the efficiency of each method, we compared the token consumption and runtime (measured by the number of API calls rather than actual elapsed time, to avoid interference from external factors such as network latency and inference queue congestion).
We conducted the experiments on the ADE dataset.
It should be noted that, although the absolute token consumption and runtime of each method may vary across different datasets, the relative cost ratios among methods remain largely consistent.
The results are presented in Table \ref{tab:9}.
CoMeL does not exhibit advantages in terms of token consumption or time cost.
This relatively high overhead is mainly attributable to our three-stage evaluation mechanism, which progressively verifies the correctness of each triple to maximize the accuracy of knowledge extraction; yet, it inevitably incurs substantial overhead.
Therefore, how to further improve the knowledge extraction performance of CoMeL while effectively reducing its overhead constitutes an important direction for future work.

\begin{table}[t]
    \centering
    \footnotesize
    \setlength{\tabcolsep}{4.8pt}
    \renewcommand{\arraystretch}{1.05}
    \begin{tabular}{ccccc}
        \toprule
        Method & Input & Output & Total & API Calls \\
        \midrule
        ChatIE & 149,973   & 21,003  & 170,976   & 1,617  \\
        EDC    & 894,940   & 146,924 & 1,041,864 & 2,001  \\
        CodeKG & 230,278   & 51,166  & 281,444   & 1,000  \\
        CoMeL  & 1,448,903 & 449,067 & 1,897,970 & 11,518 \\
        \bottomrule
    \end{tabular}
    \caption{Token consumption (including both input and output, as well as total) and API calls of different methods on the ADE dataset.}
    \label{tab:9}
\end{table}

\section{Case Study}
\label{sec:appendix-case}

\begin{figure*}[t]
    \centering
    \includegraphics[width=.98\linewidth]{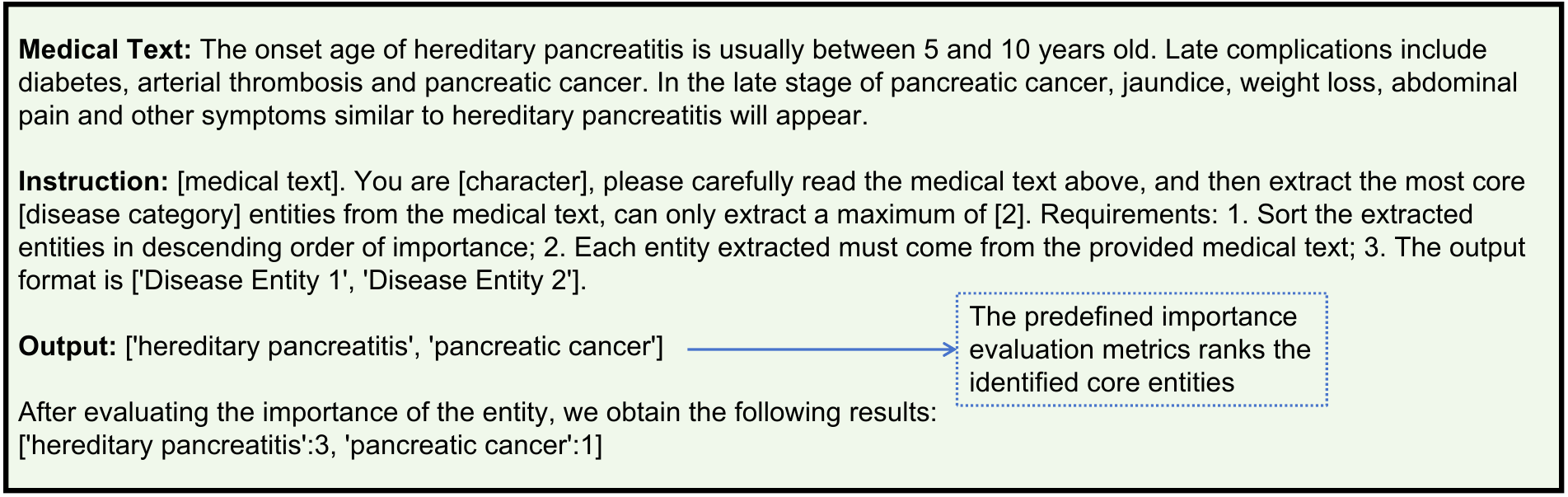}
    \caption{Extracting core entities from medical text.}
    \label{fig:5}
\end{figure*}

\begin{figure*}[t]
    \centering
    \includegraphics[width=.98\linewidth]{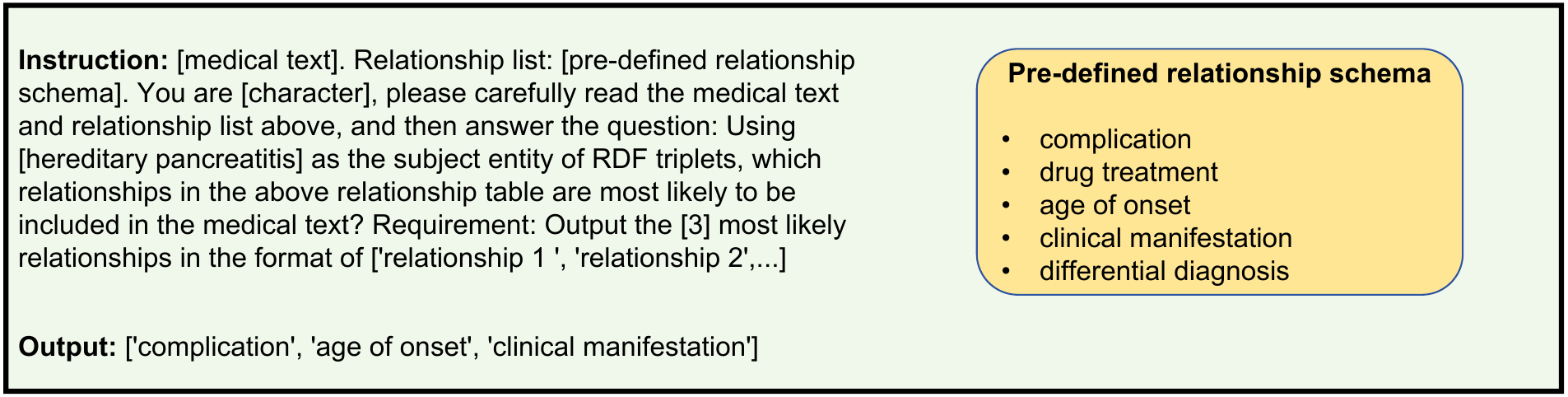}
    \caption{Searching subgraph expansion paths from predefined schema using LLMs and embedding models.}
    \label{fig:6}
\end{figure*}

\begin{figure*}[t]
    \centering
    \includegraphics[width=.98\linewidth]{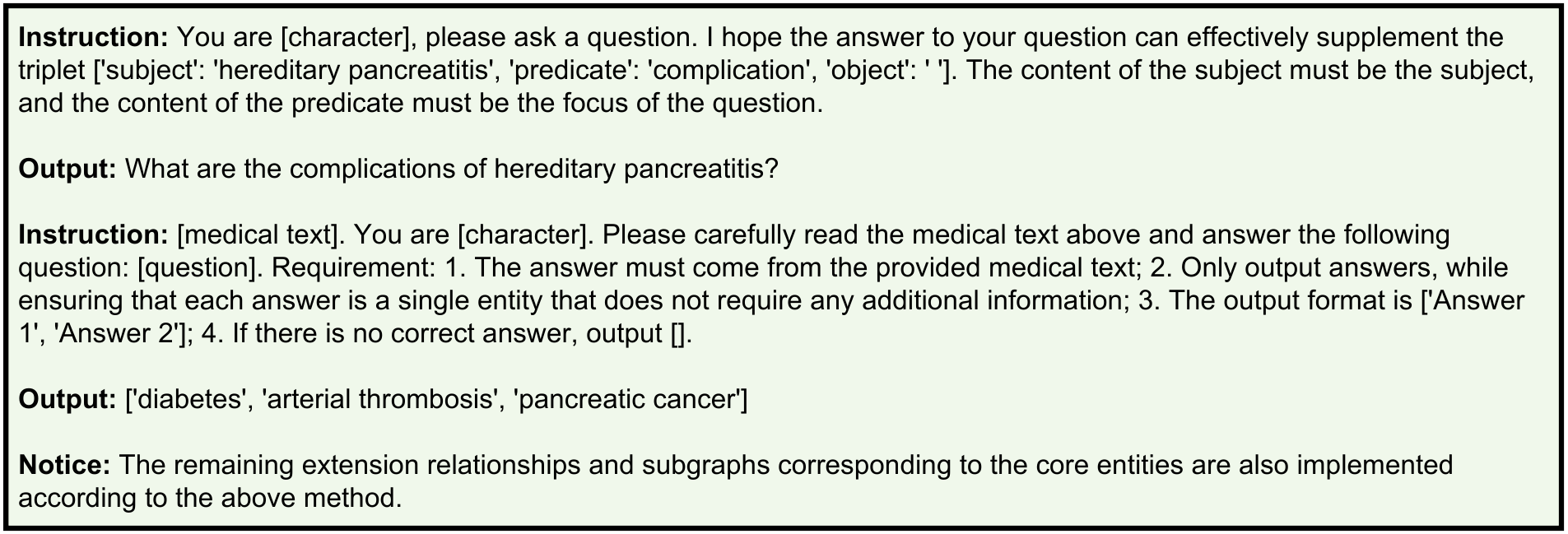}
    \caption{Constructing questions and exploring tail entity nodes.}
    \label{fig:7}
\end{figure*}

\begin{figure*}[t]
    \centering
    \includegraphics[width=.98\linewidth]{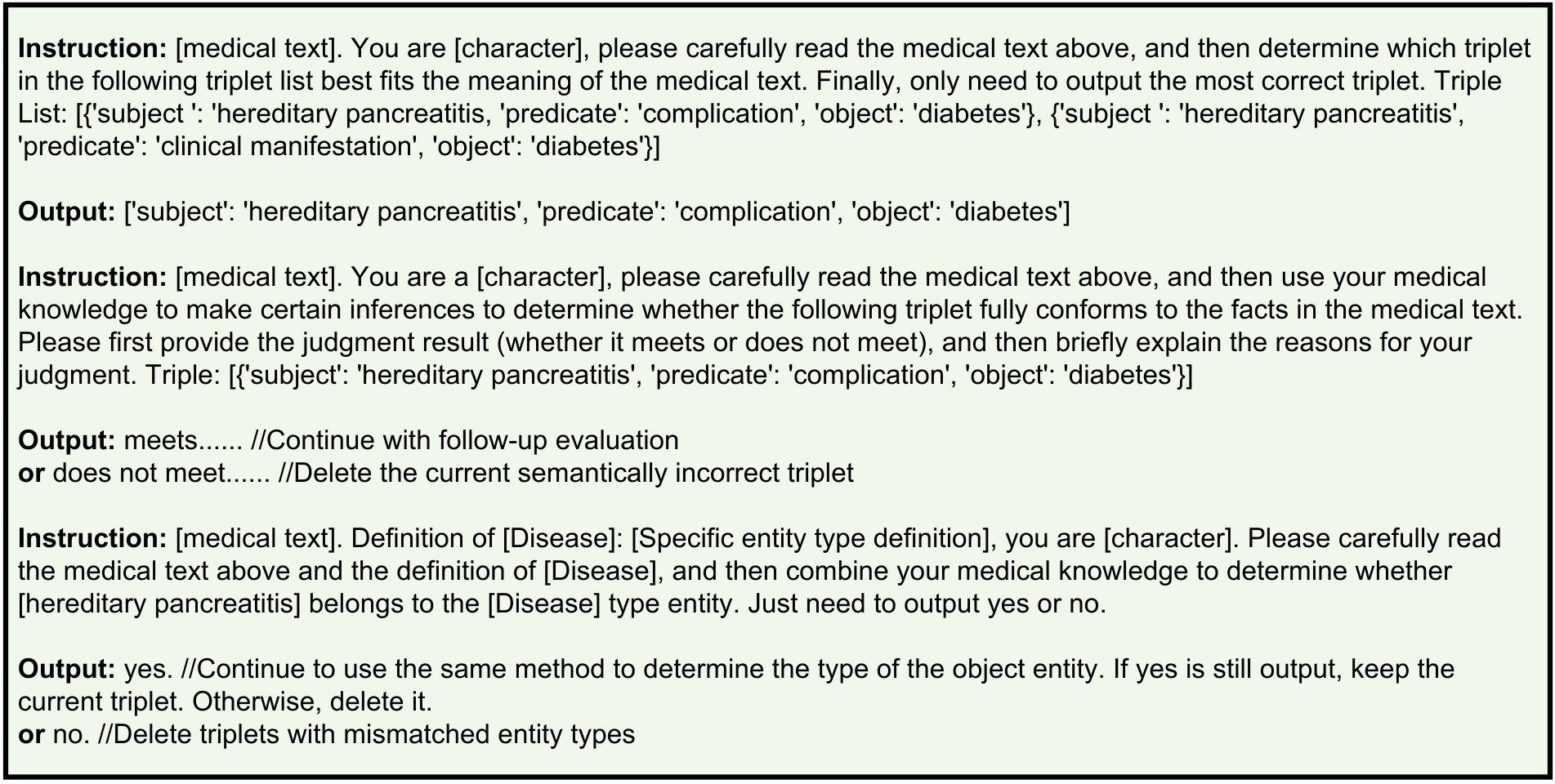}
    \caption{Verifying the correctness of subgraph results through three-stage evaluation.}
    \label{fig:8}
\end{figure*}

In this section, we present a detailed example of knowledge extraction using CoMeL, organized into four steps.
First, core entities are identified from medical texts by instructing an LLM, followed by determining the number of subgraph expansion paths for each entity via importance evaluation and ranking, as illustrated in Figure \ref{fig:5}.
Second, for each core entity, the LLM retrieves specific subgraph expansion paths by querying predefined schemas based on the medical text (embedding model-based retrieval operates analogously), as demonstrated in Figure \ref{fig:6}.
Third, the LLM generates fill-in-the-blank style questions corresponding to each core entity and its subgraph path.
It then answers these questions using the provided medical text to acquire tail entity nodes for the subgraph paths, as shown in Figure \ref{fig:7}.
Fourth, the subgraphs obtained in the preceding steps are validated, with erroneous triples (paths) eliminated, as depicted in Figure \ref{fig:8}.

